# Strategic Oscillation, Adaptive Memory, and Variable Neighborhood Search: A Framework for AI-Integrated Optimization

F. Glover[1]
G. A. Kochenberger[2]
H. Wang[3]

## Abstract

Variable neighborhood search has popularized multi-neighborhood approaches for optimization. Previously, Strategic Oscillation (SO) employed multiple neighborhoods, varied move types, assessment functions, and feasibility checks (along with other search controls). Adaptive Memory Programming (AMP) introduced additional facilities to leverage past search information in decision-making.

Rather than considering SO, AMP, and VNS as separate and/or sequential approaches, we show how they are related. VNS provides a specific approach for controlling neighborhood changes, while SO and AMP provide a more general facility for coordinating critical search components (including neighborhoods, assessments, moves, feasibility, intensification, and diversification) and for using past search information to make decisions. Thus, SO and AMP provide general principles for coordinating and learning from searches, while VNS provides a well-defined approach for multi-neighborhood search which highlights its benefits for optimization.

Building on our understanding of how these approaches relate, we present an integrated AI-based optimization approach. Within this approach, decisions about neighborhoods, assessment functions, memory, intensification, and diversification are made based on both the current search situation and past search information. Our integrated approach effectively exploits the search terrain to extend the scope of adaptively controlled search beyond what neighborhood switching alone can achieve.

[1] Entanglement, Inc., 3150 SW 38th Avenue, Suite 1250, Coral Gables, Florida, 33146, USA, fred@entanglement.ai

[2] Entanglement, Inc., 3150 SW 38th Avenue, Suite 1250, Coral Gables, Florida, 33146, USA, gary@entanglement.ai

[3] Corresponding author, A.R. Sánchez Jr. School of Business, Texas A&M International University, Laredo, Texas, 78041, USA, hwang@tamiu.edu

# 1 Introduction

Variable Neighborhood Search (VNS) is a popular approach for performing multi-neighborhood searches, based on the recognition that a solution that is locally optimal in one neighborhood may not be so in another. Switching between neighborhoods enables the discovery of better routes than those found by a single neighborhood search (Mladenović and Hansen 1997; Hansen and Mladenović 2001). Several approaches have since been developed based on this concept, including Variable Neighborhood Descent, Basic and General VNS, decomposition and parallel versions of VNS, and adaptive VNS (Hansen et al., 2010, 2021). Thus, VNS has provided a structured approach and demonstrated the usefulness of multi-neighborhood search across a wide range of applications.

Significantly, the value of using multiple neighborhoods was also recognized in earlier work. Strategic Oscillation (originally known as oscillating assignment) allowed for a structured switch between different search solutions (Glover 1977). Still a decade before VNS, a multi-neighborhood approach – involving both constructive and destructive moves – was used in an employee scheduling problem to switch between different solution assessments and to implement memory-assisted search (Glover et al., 1984). Further work on both Strategic Oscillation and Adaptive Memory Programming expanded upon this idea to include switches between move types, feasible solutions, assessment functions, and intensification and diversification strategies (Glover 1990, 1997; Glover and Laguna 1997).

As noted above, SO and AMP provide a more general approach. They manage switches between neighborhoods (alongside other search tools) and use memory to assist in making such switches. VNS provided the impetus for multi-neighborhood search to become a key area of study for optimization researchers.

This paper first outlines the advantages of the more general SO/AMP approach (including adaptations beyond neighborhood switching). Secondly, it identifies VNS’ role in structuring and promoting multi-neighborhood search approaches. These two initiatives underpin the development of a new optimization approach that coordinates a broader range of search tools.

# 2 Strategic Oscillation and Adaptive Memory

The SO method incorporates switching among various search elements (such as neighborhoods, moves, creation/elimination methods, possible/impossible situations, assessment functions, and acceptance conditions), together with strategies to focus the search (intensify) and explore new areas (diversify). Rather than following a predefined pattern, switches can be made based on the current situation/or the search direction, and information collected during the search.

This extends beyond simply switching between creation and elimination steps and sequentially visiting different neighborhoods. Indeed, different options may be suitable for different areas for switching between moves, assessing solutions, and determining whether to accept them. Rather than finding a single ‘best’ option that works across the entire search space, SO combines these options.

In the early example of multi-neighborhood search by Glover et al. (1984), the method was initially staged to use only basic move types. More sophisticated move types were then introduced once basic moves ceased to provide further improvement. Subsequently, basic moves were re-introduced and alternated with advanced moves, following changes in the search process.

This approach provided greater flexibility than visiting different neighborhoods sequentially. It dynamically altered the relative probabilities of choosing each of the three different basic move types. After incorporating advanced move types following improvements with basic moves, the approach occasionally permitted moves that led to deterioration in solution quality, as in later SO and AMP approaches. Rather than being defined independently, neighborhoods were integrated with move type, assessment, acceptability criteria, and information storage to control the search.

In the next step of this evolution, controlled switching between neighborhoods was used in critical event tabu search to solve multi-dimensional knapsack problems (Glover and Kochenberger 1996). Probabilistic tabu search was applied to the design of telecommunication networks (Xu et al. 1996). It was subsequently coupled with statistical analysis to identify suitable parameter values for generating probability estimates (Xu et al. 1998). Later work analyzed different ways of combining neighborhoods and demonstrated that, in addition to characteristics of individual neighborhoods, relationships between neighborhoods can also be highly significant (Lu et al. 2011).

These works show that various multi-neighborhood approaches have been developed across a range of research areas. Within the SO approach, neighborhood variation was integrated into a more extensive mechanism that dynamically controls the search process.

The adaptive memory component of AMP, which derives from tabu search, pioneered both short- and long-term memory (Glover 1989, 1990). AMP extended these ideas to store information on recent moves, common features, best solutions, areas, and how well various searches perform under different circumstances (Glover 1997).

These approaches introduced the use of different time-scales for different functions. Short-term memory was used to avoid revisiting areas, and intermediate-term memory was used to assist in further exploring good quality solutions and/or features. Long-term memory further assisted in exploring new (less visited) areas. Memory was also used to highlight areas, move types, assessment methods, and/or search orders that should receive more focus.

Still later in this evolution, previous search information via AMP was used in solving global optimization problems to assist in searching through complicated ‘allowed’ areas (Lasdon et al. 2010). This design was used to determine how infeasible solutions are handled and to control the extent to which intensification and diversification strategies are used.

## 3 Relationship to Variable Neighborhood Search

VNS introduced several innovations – providing a framework for structuring diverse neighborhoods, associating neighborhoods with solution improvement, allowing for problem-specific neighborhoods and supporting many different neighborhood types. Most critically, it alerted the optimization community to the possibility of structuring multiple neighborhoods to form both efficient and adaptable processes (Hansen and Mladenović 2001; Hansen et al. 2021).

VNS focuses largely on defining, sequencing, and using neighborhoods, while SO and AMP also consider when to alter aspects of the search process, such as assessment, transition rules and constraints, and areas of focus. This added consideration of how past search information can inform these decisions makes it possible to flexibly modify the processes for creating, assessing, selecting, and controlling neighborhoods.

However, VNS most clearly and powerfully developed the notion of using structured diversity in neighborhoods. Adaptive VNS can exploit both SO and AMP approaches – continuing to use the original VNS processes but adapting their use based on performance and situation. Summary details of how SO, AMP, and VNS complement each other are given in Figure 1 of the Appendix.

# 4 Opportunities for Integration

Opportunities to enhance search using predefined neighborhoods are highlighted below. Although predefined neighborhoods are often successful, especially when the search examines solutions close to a good one, there are situations where redefining neighborhoods can prove beneficial (for instance, after periods of poor search performance). Similarly, small neighborhoods can be effective initially, but become less so once their internal structure has been fully explored. Finally, a neighborhood that performs only reasonably well on its own can become useful after modifying other search elements, thereby triggering a change in search state.

Memory can be used to store information about neighborhoods’ effectiveness (amongst other information) to determine when it may be appropriate to modify search practice from a pre-defined neighborhood. Pre-defined neighborhoods can continue to be used as a base approach for search.

As noted above, large neighborhoods can provide useful information but at a high cost. Controllers can assess whether the anticipated benefits of exploring such neighborhoods outweigh their costs. Appropriate combinations of this assessment with various search strategies (for example, generating alternative candidate solutions, sub-neighborhoods, pseudo-evaluations and/or distributed searches) can then be employed. Again, rather than avoiding costly neighborhoods entirely, AMP uses them appropriately – based on both current and past search information to decide when to do so.

Many existing VNS approaches use information to dynamically modify search practices (such as solution quality and/or neighborhoods) and/or to assess neighborhood effectiveness. AMP extends these approaches by incorporating additional information from memory – relating to both the search context and across multiple time points. This aids in recognizing when different neighborhoods are (or are not) effective for different search phases (for example, diversification, recovery, intensification and/or plateauing). AMP can also identify sets of neighborhoods whose joint effectiveness exceeds that of individual neighborhoods. Summary information on how extended SO–AMP functionality can further enhance existing VNS approaches is provided in Table 1.

It should be mentioned that hyper-heuristics, as developed later, also select from a range of heuristics to guide search (Burke et al., 2013). Reinforcement learning likewise uses experience to learn suitable search actions (Sutton and Barto, 2018). Although distinct from AMP, these procedures also address how best to use past information to optimize future search practices.

Table 1. Opportunities for integrating VNS with SO and AMP.

| VNS mechanism | SO–AMP extension | Guiding information |
| --- | --- | --- |
| Neighborhood sequence | Context-dependent neighborhood selection | Improvement, cost, diversity, and stagnation |
| Shaking and local improvement | Adaptive allocation between disruption and refinement | Search phase, solution quality, and computational budget |
| Feasibility handling | Controlled movement among feasibility states and penalties | Constraint violations and success of restoration procedures |
| Neighborhood scores | Multi-timescale adaptive memory | Recency, frequency, elite attributes, and contextual performance |
| Sequential neighborhood use | Adaptive sequencing, cooperation, or parallel execution | Complementarity, expected value, and available resources |
| Neighborhood-focused control | Joint adaptation of neighborhoods, evaluations, and search regimes | Search state, trajectory history, and strategic priorities |

# 5 AI-Integrated Optimization Framework

AI-integrated optimization as conceived here is an approach in which existing optimization methods are used to both generate and evaluate alternative options. Control systems then manage the deployment of these options. Note that this does not involve using a generic machine learning approach to replace mathematical and/or problem-specific knowledge.

Six types of components make up the AI-Integrated system. Neighborhood components modify existing options. Intensification components identify areas for further investigation. Diversification components identify new areas for investigation. Evaluation components use a range of different tools (such as objectives, constraints, and/or alternative metrics) to assess options. Memory components store details relating to when, how often, and how good options are (amongst other information). Finally, a control component determines which components to use and how to distribute processing resources.

Within this integration, standard VNS provides methods for defining and using neighborhood components. SO provides a generic control strategy. AMP provides expert advice. A standard VNS approach defines a particular neighborhood strategy. Adaptive VNS modifies this strategy based on information on component performance. Additional flexibility is also provided within the system to adapt evaluation, constraint handling, intensification, and diversification strategies.

Initially, a controller analyses the current status of a search – for example, considering option quality, constraint satisfaction, option variety, and remaining resources. It then accesses information stored in memory. Based on this information, the controller selects and executes one or more system components. Following execution, results are stored. The controller then determines whether to continue using the existing system or switch to another. Component selection is made using a variety of approaches, including predefined rules, performance information, context-aware bandits, and/or reinforcement learning. Additional system complexity is introduced only if it yields sufficient performance benefits to offset the extra costs of setting up and optimizing such systems – together with any loss in ease of understanding.

As noted in Table 1, this approach facilitates the parallel execution of multiple system components. Memory and control components determine both what information is exchanged between system components and how resources are distributed. Figure 2 (Appendix) shows an example of the system design.

## 6 Research Priorities

Several aspects need to be addressed. First, component performance must be analyzed. Poorly performing neighborhoods can still be beneficial (for example, close to a viability limit or following a change in another component that alters the solution). Rather than simply analyzing average component performance, studies should also track the sequence of neighborhoods and components used during a search.

Second, actions should be analyzed. Sometimes actions do not immediately improve solutions – but can enable effective searching for later components. Analysis should therefore assess both action sequences and long-term effectiveness – and compare any improvements achieved with respect to computing costs.

Third, different approaches to dynamically adapting searches should be analyzed against suitable reference points. Both static VNS, basic AMP and bandit strategies, together with learned approaches, should be analyzed using equivalent computing resources. Ablation analysis should then determine the individual benefits of extra neighborhoods, memory, learning, and parallelism.

Finally, parallel search methods should analyze how effectively they combine self-directed and collaborative searching. Effective communication, shared memory, load balancing, coordination, and maintaining diversity all influence search effectiveness. Analyses should provide information on solution quality, runtime, function evaluations performed, adaptation costs, and both effectiveness and ease of understanding – alongside assessing how well approaches scale.

## 7 Conclusion

SO and AMP together provide a generic approach to control adaptive search, giving a methodology for selecting neighborhoods, move types, assessment functions, and search strategies – using memory to inform these decisions. Before the development of VNS, multiple neighborhoods were used together with both constructive and destructive moves, as well as memory-assisted control (within SO).

Later, VNS structured the use of different neighborhoods, developed a range of algorithms, and showed that this approach was widely applicable. It also brought multiple neighborhood search approaches to prominence.

Our integrated AI-based approach exploits both approaches. VNS provides well-established neighborhoods. SO manages additional search elements, and AMP translates experience to inform search. Rather than simply adding new neighborhoods to existing search approaches, our integrated approach intelligently selects, assesses, orders, and combines neighborhoods (and other search elements) based on both current search information and past search experience.

Figure 1. Complementary roles of Strategic Oscillation, Adaptive Memory Programming, Variable Neighborhood Search, and AI-integrated optimization.

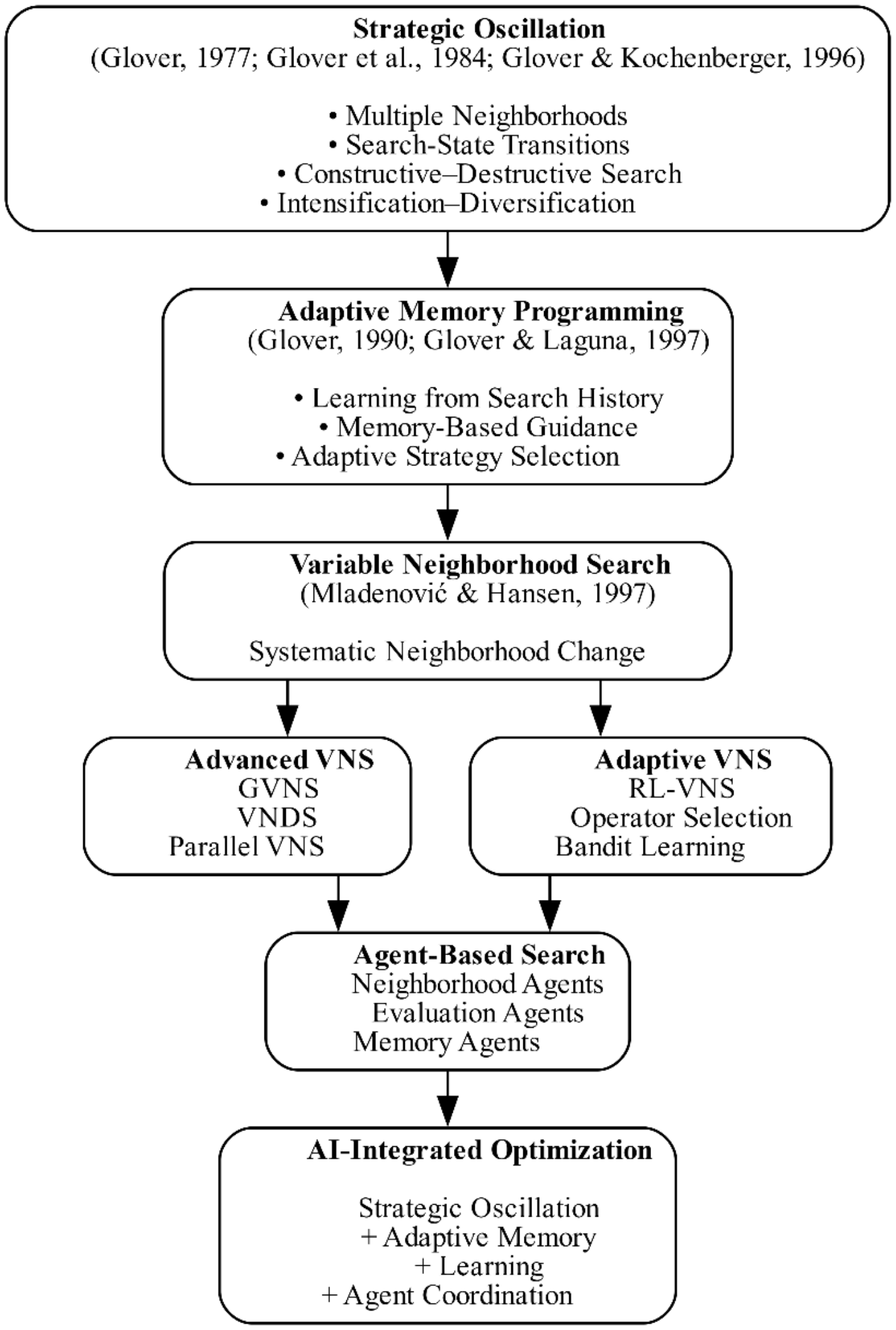

Figure 2. Illustrative AI-integrated optimization architecture.

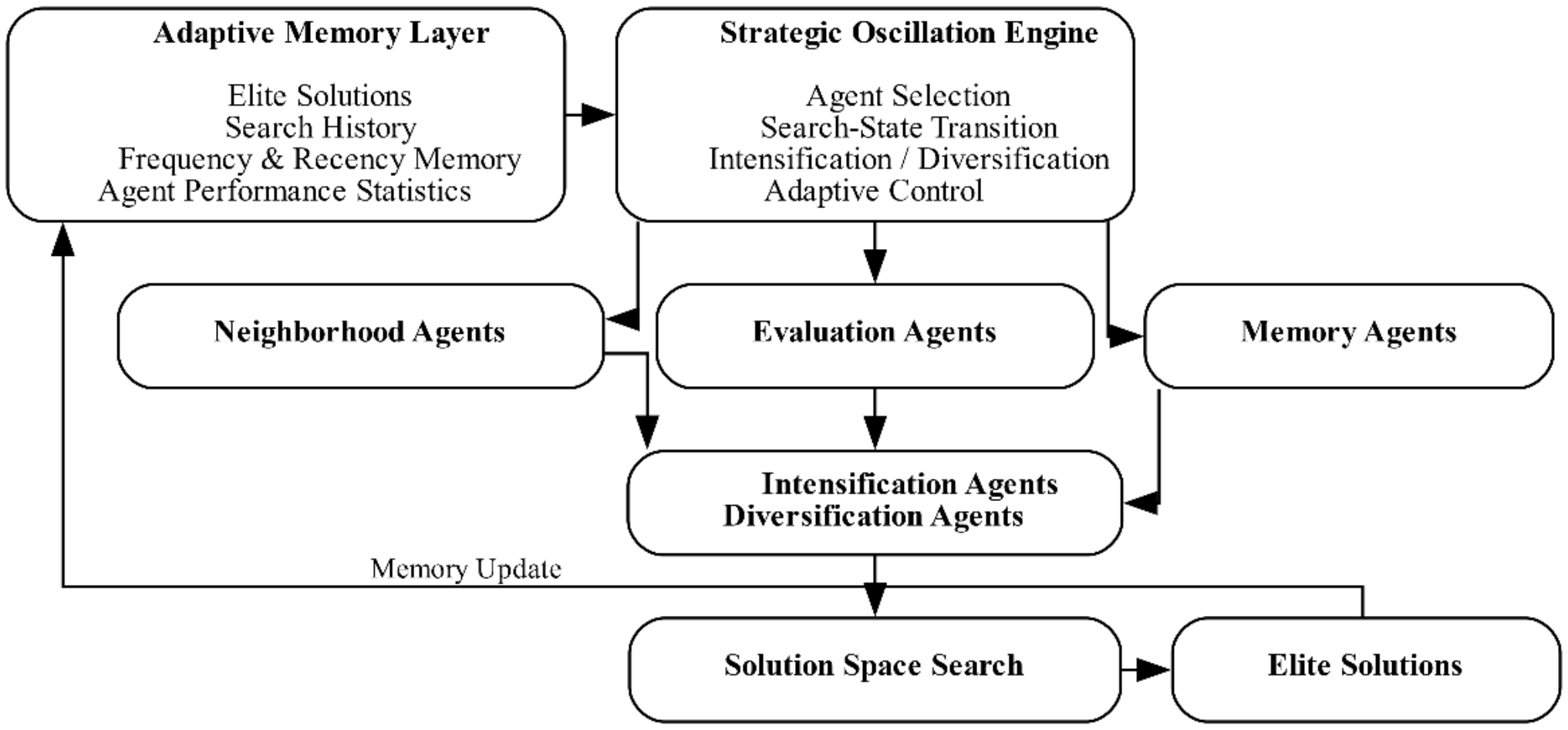

## Use of artificial intelligence

This paper used an AI tool to locate additional relevant VNS references and indicate how they provide further connections and contrasts between VNS and the SO and AMP methods. Grammarly and Office 365 Copilot performed grammatical corrections, proofreading, and helped with restructuring. The authors critically and independently reviewed the manuscript's contents.